\documentclass[conference]{IEEEtran}
\IEEEoverridecommandlockouts

\usepackage{cite}
\usepackage{amsmath,amssymb,amsfonts}
\usepackage{algorithmic}
\usepackage{graphicx}
\usepackage{textcomp}
\usepackage{xcolor}
\usepackage[hyphens]{url}
\def\BibTeX{{\rm B\kern-.05em{\sc i\kern-.025em b}\kern-.08em
    T\kern-.1667em\lower.7ex\hbox{E}\kern-.125emX}}
\begin{document}

\title{A Workforce Agent for Labor Market Question and Answering%
\thanks{Author's accepted manuscript. R. Gupta, M. Reddy, and Y. Yerastov,
``A Workforce Agent for Labor Market Question and Answering,''
in \textit{2025 IEEE International Conference on Big Data (BigData)},
pp. 6335--6342, 2025. DOI: 10.1109/BigData66926.2025.11400733.
Published version: \protect\url{https://doi.org/10.1109/BigData66926.2025.11400733}.
\textcopyright~2025 IEEE. Personal use of this material is permitted.
Permission from IEEE must be obtained for all other uses, in any current
or future media, including reprinting/republishing this material for
advertising or promotional purposes, creating new collective works, for
resale or redistribution to servers or lists, or reuse of any copyrighted
component of this work in other works.}
}

\author{\IEEEauthorblockN{Raghav Gupta}
\IEEEauthorblockA{\textit{Cornerstone AI Labs} \\
\textit{Cornerstone OnDemand}\\
Dublin, California, USA \\
raghavgupta@csod.com}
\and
\IEEEauthorblockN{Mohan Reddy}
\IEEEauthorblockA{\textit{Cornerstone AI Labs} \\
\textit{Cornerstone OnDemand}\\
Dublin, California, USA \\
mreddy@csod.com \\[0.5ex]
\textit{Stanford University}\\
Stanford, California, USA \\
mohan.reddy@stanford.edu}
\and
\IEEEauthorblockN{Yuri Yerastov}
\IEEEauthorblockA{\textit{Cornerstone AI Labs} \\
\textit{Cornerstone OnDemand}\\
Dublin, California, USA \\
yyerastov@csod.com}
}

\maketitle

\begin{abstract}

The global labor market is in constant flux, driven by technological advancement, demographic change, and evolving skill dynamics. These shifts intensify the complexity of workforce analysis, as organizations seek to answer nuanced, multi-step questions concerning hiring bottlenecks, competitive signals, emerging skill needs, and organizational redesign. Yet today's analytics remain dominated by fixed dashboards and coarse supply-demand views; they rarely handle open-ended queries or produce decision-ready answers with reproducible provenance. We introduce Ishara, an agentic system novel for workforce and labor-market question answering. Ishara connects to a large-scale, governed data lake of job postings, resumes, and company metadata, augmented by specialized workforce tools. It interprets natural-language questions, decomposes them into executable analytical plans, invokes labor market tools, generates Text2SQL, and applies structural guardrails through a SQL-to-AST pipeline to ensure consistency across standardized organizational taxonomies and the safe querying of databases. The results are synthesized into dynamic, interactive visualizations and narrative reports grounded in traceable empirical data. We detail the system architecture and key engineering decisions underpinning its design, positioning Ishara to catalyze the next generation of autonomous, data-driven workforce intelligence systems.

\end{abstract}


\section{Introduction}

The global labor market is undergoing unprecedented transformation. The agentic AI market alone is projected to surge from \$5.1 billion in 2024 to \$47.1 billion in 2025, a nearly 10-fold increase, with predictions of a trillion-dollar "digital labor" market emerging \cite{bytebridge2025, salesforce2025}. This explosive growth coincides with dramatic shifts in employment patterns: entry-level positions in AI-exposed sectors have declined by 20\% for workers aged 22-25, while STEM jobs have expanded by nearly 50\% from 2010 to 2024 \cite{harvard2025, stanford2025}. Organizations now face the dual challenge of navigating these seismic shifts while making critical workforce decisions with incomplete information.

Consider a Fortune 500 company attempting to understand whether their AI transformation strategy aligns with market trends. They need answers to complex, multi-faceted questions: "How are our competitors restructuring their engineering teams? Which emerging skills are becoming critical in our industry? What retention strategies are most effective for AI talent?" Traditional labor market analytics tools dominated by static dashboards and pre-configured reports fail catastrophically at such nuanced inquiries. Current platforms like Lightcast and Textkernel aggregate billions of job postings but require users to navigate rigid interfaces, precluding the kind of exploratory, context-aware analysis that modern workforce planning demands \cite{lightcast2025, textkernel}.

The emergence of Large Language Models (LLMs) has created an unprecedented opportunity to bridge this gap. Recent advances in Text2SQL technology have achieved remarkable accuracy in translating natural language to structured queries, with frameworks like Datrics Text2SQL demonstrating the feasibility of RAG-based approaches for complex database interactions \cite{datrics2025}. Simultaneously, the success of agentic systems in enterprise environments with Microsoft's Copilot reporting 70\% productivity increases and customer service agents resolving 80\% of queries autonomously suggests that AI agents can handle sophisticated analytical tasks \cite{bytebridge2025}.

Yet despite these technological advances, no existing system adequately addresses the unique challenges of labor market intelligence at scale. General-purpose BI agents like ThoughtSpot Spotter and Wren AI lack the domain-specific understanding required for workforce analytics \cite{thoughtspot_spotter, wren_ai}. HR-focused tools like Visier's Vee operate exclusively on internal organizational data, missing the broader market context essential for strategic decision-making \cite{visier}. Most critically, none of these solutions can seamlessly integrate vast external labor market datasets with company-specific context while maintaining the governance, security, and interpretability required for enterprise deployment.

We present Ishara, a specialized agentic system that fundamentally reimagines how organizations interact with labor market data. Unlike existing solutions that force users to adapt to rigid query interfaces or settle for superficial insights, Ishara enables natural, conversational exploration of complex workforce questions while maintaining rigorous data grounding and governance. Our key contributions include:

\begin{itemize}
\item \textbf{Domain-Aware Query Decomposition}: A planning module that automatically decomposes vague, multi-step workforce questions into structured analytical workflows, leveraging deep understanding of labor market semantics and relationships.

\item \textbf{Governed Text2SQL Generation}: A specialized Text2SQL pipeline specifically optimized for labor market databases, incorporating schema-aware validation, business rule enforcement, and automatic handling of normalized taxonomies (job titles, skills, company hierarchies).


\item \textbf{Interactive Visualization Synthesis}: Automatic generation of context-appropriate visualizations and narrative explanations, transforming raw query results into actionable intelligence tailored to the user's role and decision context.

\item \textbf{Reports Grounded in Data-Driven Results}: Generation of interactive, evidence-based reports derived from large-scale labor market datasets, ensuring interpretability, traceability, and analytical rigor across all outputs.
\end{itemize}

\section{Related Work}

The challenge of making labor market data accessible through natural language interfaces sits at the intersection of multiple research domains. We organize our review around four key areas: the evolution of labor market analytics platforms, the emergence of agentic AI in workforce contexts, advances in Text2SQL technology, and the broader landscape of conversational business intelligence.

\subsection{Labor Market Analytics Platforms}

Traditional labor market intelligence has been dominated by aggregation-based platforms that collect and structure massive datasets but offer limited analytical flexibility. Lightcast (formerly Emsi Burning Glass) processes millions of job postings daily to provide labor market insights through predetermined dashboards and reports \cite{lightcast2025}. Similarly, Textkernel's platform maintains a repository of over 3 billion historical job postings, enabling regional and industry-level supply-demand analysis \cite{textkernel}. While these platforms excel at data collection and basic aggregation, they suffer from fundamental limitations: (1) rigid query interfaces that prevent exploratory analysis, (2) inability to handle company-specific context or proprietary data integration, and (3) lack of semantic understanding that would enable nuanced interpretation of user intent.

Recent platforms have attempted to address these limitations through enhanced visualization and limited natural language features. LinkedIn Talent Insights \cite{linkedin_talent_insights} provides competitive intelligence through curated metrics but remains constrained to predefined analytical paths. Indeed Hiring Lab \cite{indeed_hiring_lab} offers economic research but lacks interactive querying capabilities. The fundamental architecture of these systems, built around static schemas and predetermined metrics, prevents them from adapting to the diverse, evolving questions that modern workforce planning demands.

\subsection{Agentic AI in Enterprise and Workforce Contexts}

The rapid adoption of AI agents in enterprise settings provides crucial context for understanding Ishara's potential impact. Recent data shows that 90\% of hospitals plan to adopt AI agents by 2025, while financial institutions report 38\% profitability increases through agent deployment \cite{allaboutai2025}. In the workforce domain specifically, several categories of agents have emerged:

\textit{HR Copilots and Internal Analytics}: Visier's Vee exemplifies a leading approach in conversational HR analytics, enabling natural language queries over internal workforce data \cite{visier}. However, Vee and similar systems (Workday's assistant, Oracle's Digital Assistant \cite{workday_assistant, oracle_digital_assistant}) operate exclusively on proprietary organizational data, missing the external market context crucial for strategic decisions. Their architecture assumes clean, well-structured internal databases and cannot handle the complexity of multi-source labor market data.

\textit{Recruitment Automation Agents}:  Several platforms like Paradox.ai, Eightfold.ai, and HireVue \cite{paradoxai, eightfoldai, hirevue} have deployed agents for candidate screening and engagement, with some reporting 90\% reductions in time-to-hire \cite{bytebridge2025}. While successful in narrow operational tasks, these agents lack the analytical depth required for strategic workforce planning and cannot answer complex questions about market trends or competitive positioning.

\textit{Emerging Digital Labor Paradigm}: Harvard's Digital Data Design Institute and other researchers argue that AI agents represent a new category of "digital talent" requiring novel integration strategies \cite{hbr2025}. This perspective is particularly relevant for Ishara, as it must operate in environments where human analysts and AI agents collaborate on workforce decisions.

\subsection{Text2SQL: From Academic Research to Production Systems}

The translation of natural language to SQL has seen remarkable progress, particularly with the advent of large language models. The evolution can be characterized through several paradigmatic shifts:

\textit{From Rule-Based to Neural Approaches}: Early Text2SQL systems relied on template matching and syntactic parsing. Modern approaches leverage transformer architectures, with recent work showing that LLMs can achieve high accuracy through careful prompt engineering and few-shot learning \cite{state_text2sql2024}. The Datrics Text2SQL framework demonstrates how RAG-based approaches can further improve accuracy by incorporating domain documentation and example queries \cite{datrics2025}.

\textit{Benchmark-Driven Development}: The Spider benchmark (2018) \cite{yu2018spider} and its successors (Spider 2.0, BIRD-SQL \cite{lei2024spider, li2024bird}) have driven significant improvements in cross-domain SQL generation. Recent systems achieve over 86\% accuracy on Spider's test set, though real-world performance often lags due to domain-specific challenges \cite{lei2024spider}.

\textit{Production Challenges}: Despite academic progress, deploying Text2SQL in production remains challenging. Key issues include: (1) handling database schemas with hundreds of tables and complex relationships, (2) incorporating business rules and domain constraints not explicit in the schema, (3) managing ambiguous user intent and underspecified queries, and (4) ensuring query efficiency and preventing costly full-table scans. Our work addresses these challenges specifically for labor market databases through specialized schema encoding and constraint validation.

\subsection{Conversational Business Intelligence}

The broader landscape of conversational BI provides important context for Ishara's design decisions:

\textit{General-Purpose BI Agents}: ThoughtSpot Spotter represents the current frontier in generative BI, offering autonomous analyst capabilities across structured and unstructured data \cite{thoughtspot_spotter}. Wren AI provides open-source alternatives with semantic modeling layers for improved SQL precision \cite{wren_ai}. However, these systems optimize for general business metrics and lack the specialized knowledge required for workforce analytics, understanding of job taxonomies, skill relationships, and labor market dynamics.

\textit{Semantic Layer Innovation}: Recent work on semantic query processing, exemplified by systems like LOTUS, introduces declarative operators for LM-based filtering and aggregation \cite{lotus2024}. The TAG (Text-And-Generate) paradigm argues that pure Text2SQL is insufficient for complex analytical tasks, advocating for hybrid approaches that combine logical and semantic reasoning \cite{tag2025}. Ishara builds on these insights, implementing a hybrid architecture specifically optimized for workforce questions.

\textit{Multimodal and Interactive Systems}: Emerging research explores multimodal interfaces that combine text, voice, and visual inputs for data exploration. While not yet mature for production deployment, these approaches inform Ishara's interactive visualization synthesis and suggest future evolution paths.







By addressing these gaps, Ishara represents a significant advancement in making labor market intelligence accessible, actionable, and trustworthy for organizations navigating the future of work.

\section{Labor Market Data Lake}
Our proprietary data lake serves as the foundational data repository for Ishara, comprising an extensive collection of anonymized job postings, resume data, company profiles, among other labor market entities, reflecting a substantial segment of global labor market activity. The data is sourced from global job boards, resumes, courses via web scraping, APIs, proprietary data services, census data, and stored as an encrypted lakehouse with access controls. Data is processed on Databricks \cite{databricks_website} for large-scale ETL and analytics.

For the purpose of this system, we take a subset of global data comprising of 200M jobs, 100M resumes and 20k companies with selected fields. Job titles, skills and company names present in the data are normalized i.e. are categorized to our predefined company categories.  Following are the fields present in the selected subset of the database:

a. Job Postings: job title, city, state, country, skills extracted from the job description, job posting create date, company name and id

b. Resumes or profiles: current job title, city, state, country, company name and id, job function, skills extracted from the profile's experiences in recent years

c. Companies: company name, industry, employees count, NAICS code

\section{Ishara: Architecture and Design}

\begin{figure*}[htbp]
\centerline{\includegraphics[scale=0.10]{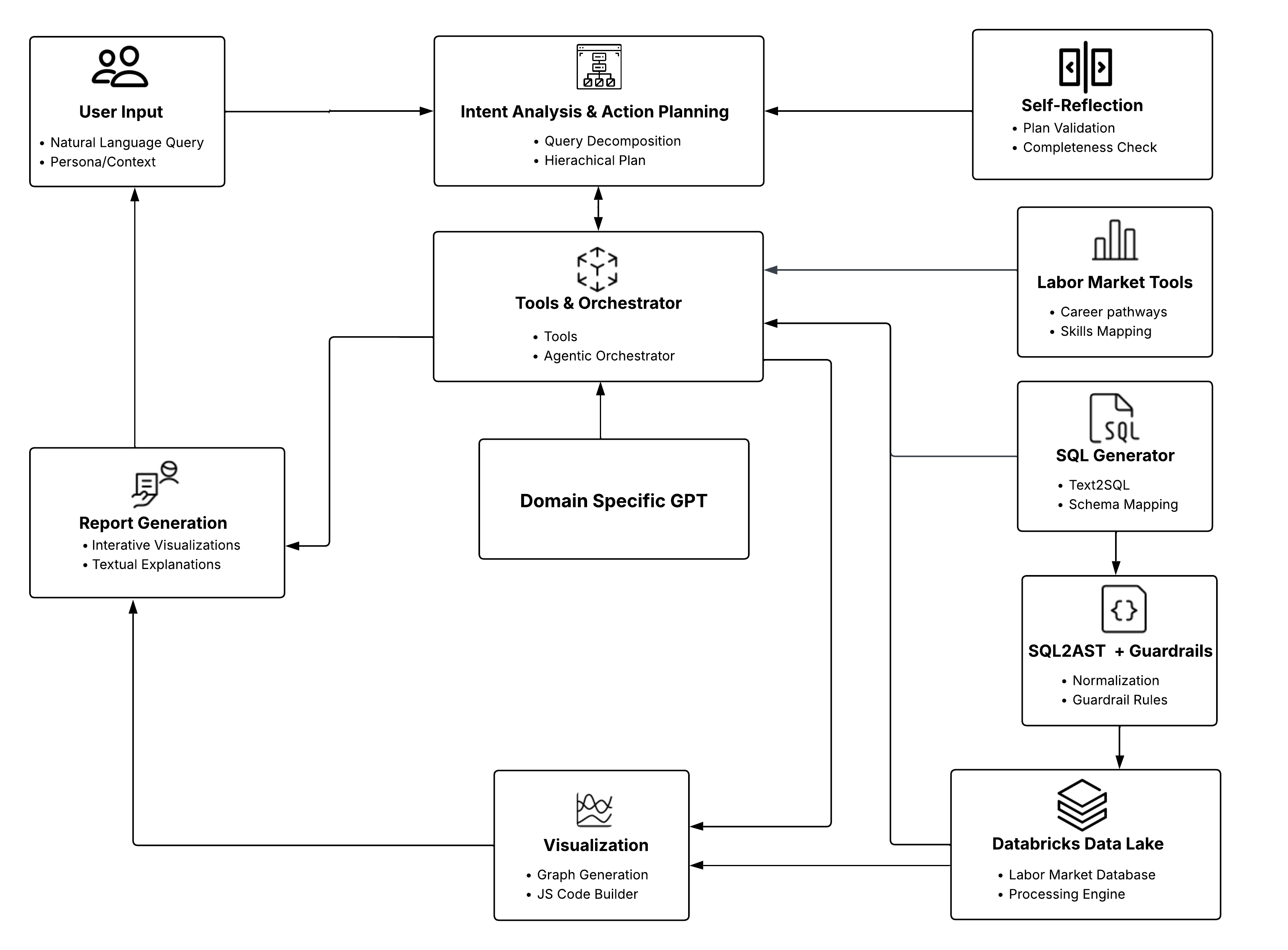}}
\caption{Architecture of Ishara}
\label{ishara-architecture}
\end{figure*}

Figure \ref{ishara-architecture} shows the artchitecture of Ishara.

Ishara accepts a free-form user query, accompanied by an optional persona specification (e.g., analyst or executive), and generates a comprehensive analytical report. The system first derives a concise heading summarizing the query intent, followed by a hierarchical action plan consisting of primary objectives and corresponding sub-tasks. Each executable component of this plan is processed through a hybrid agentic–governed pipeline designed to balance autonomy with control and compliance.

For each action plan, the agent accesses a suite of labor market tools to execute the defined tasks. Among these, one tool is responsible for querying the labor market data lake by generating a structured SQL command. This SQL query is then converted into an Abstract Syntax Tree (AST) to enforce guardrails, schema-level and field-specific constraints before being recompiled into validated SQL. The query executes remotely on Databricks, and the resulting data are retrieved for further processing.

Subsequently, the system generates dynamic, interactive graph code based on the retrieved data and the corresponding action plan. Alongside the visual output, Ishara produces textual explanations that interpret the graphs and summarize the key findings. For each action plan, the system presents the action heading, explanatory description, interactive visual representation, and tabular data results. The following subsections elaborate on each module in detail.

\subsection{User Input}
\subsubsection{User persona context}
It is utilized to tailor the system's responses to the user's role and informational needs. For instance, an analyst persona receives output expressed in data-centric language, often accompanied by detailed visualizations and statistical summaries. In contrast, an executive persona is presented with concise, action-oriented insights that emphasize strategic interpretation over technical depth.

In future iterations of Ishara, when the system is integrated into a full product environment, the persona input could be automatically derived from user metadata. This metadata may include information such as the individual's current job title, skills, organizational affiliation, career objectives, or assigned tasks. Incorporating such context would enable Ishara to generate more personalized, contextually relevant analyses and recommendations, further bridging the gap between workforce intelligence and user intent.

\subsubsection{User input query}
It represents the natural language question posed by the user to the system. This query serves as the primary driver for Ishara's pipeline. The complexity of user queries can vary significantly depending on the user's intent, domain expertise, and analytical needs. Examples of user queries across three levels of complexity:

\begin{itemize}

\item Easy (L1): \textit{“What are the most in-demand job titles in California?”}

\item Intermediate (L2): \textit{“Identify companies showing steady monthly growth for Cybersecurity Analysts in US in the last 12 months.”}

\item Difficult (L3): \textit{“Identify emerging occupations that require a mix of AI and healthcare skills across different countries.”}

\end{itemize}

\subsection{Action Plan Index}

Answering labor market queries typically requires a multi-dimensional analytical approach. For instance, a seemingly simple query such as \textit{“What are the top skills required for Machine Learning Engineers?”} can be decomposed into several complementary analytical dimensions, including identifying the most frequently mentioned skills in relevant job postings, analyzing quarterly or monthly trends in skill demand, detecting emerging or declining skills, and comparing these patterns across industries and regions. Users may not always be aware of these implicit dimensions, making the Action Plan Index a crucial mechanism for expanding and structuring their initial intent into a comprehensive set of analyses. 

Another example, a query such as \textit{“How is Generative AI impacting the retail industry?”} must likewise be expanded into several analytical parts for meaningful interpretation.





Action Plan Index prompt contains the tools available including the schemas of the tables in the data lake. Leveraging this contextual input, the model generates a hierarchical index in JSON format, consisting of nested points and subpoints. Each JSON element with a non-empty description is treated as an actionable analytical task, while elements without descriptions serve as headings for display.

All action plans are handled asynchronously, enabling parallel execution of subtasks and reducing latency during report generation.

\subsection{Tools and Orchestrator}
Some of the data science services of our company are integrated into Ishara's agentic framework such as:

\begin{itemize}

\item Normalization: Categorizes free-form text inputs of job titles, skills, industries, and companies into standardized taxonomies aligned with the company's classification system.

\item Trending Skills: Identifies both emerging and declining skills associated with a given normalized job title.

\item Job Title to Skills: Generates a ranked list of the most relevant skills corresponding to a normalized job title.

\item Career Pathways: Determines the most frequent job transitions between normalized job titles.

\item Skill Extraction: Extracts and normalizes skill entities from unstructured text descriptions, such as job postings, resumes or courses.

\item Data Lake Querying: Serves as the most frequently invoked tool in Ishara's pipeline. It allows the system to retrieve structured labor market data by generating and executing SQL queries over the data lake. This process is detailed further in the subsequent subsection.

\end{itemize}

\subsection{Data Lake Querying / Text2SQL}
The prompt contains the user context, query, action plan, and table schemas to generate a single executable SQL statement. The prompt also instructs the model to include sorting wherever applicable and LIMIT of 50k rows. 

Following generation, the SQL is parsed into an Abstract Syntax Tree (AST). Converting SQL into an Abstract Syntax Tree (AST) provides a structured, semantic representation that enables advanced analysis, manipulation, and optimization of queries \cite{kumar2022deep, neumann2011efficient}. In Ishara, the SQL$\rightarrow$AST conversion serves two primary purposes of normalizing values for certain fields, and enforcing guardrail rules.

i. Normalization: Because data-lake fields such as job titles, skills, companies, and industries are stored against standardized (company-aligned) taxonomies, queries touching these fields must operate on normalized values. Rather than relying on the agent to always call a separate tool, Ishara abstracts target fields and literals in the AST, normalizes the literals, and then rewrites the SQL. This ensures that the SQL commands run are effective without the risk of agent-side omissions.

ii. Guardrails: The following guardrails form a multilayered security and governance framework. They prevent unauthorized data modification, mitigate risks of unintended system state changes, and ensure that Ishara's data access remains transparent, auditable, and compliant with enterprise-grade safety standards. Applying them at the AST level enables granular inspection and control before any command is executed.

Only read-only operations are permitted within Ishara's execution environment. The system explicitly allows standard SELECT statements, Common Table Expressions (WITH), and set operations such as UNION, EXCEPT, and INTERSECT. All forms of data manipulation or definition are strictly disallowed. This includes Data Manipulation Language (DML) commands such as INSERT, UPDATE, DELETE, MERGE, and REPLACE; Data Definition Language (DDL) commands like CREATE, DROP, ALTER, TRUNCATE, and RENAME; control or procedural statements (SET, USE, CALL, EXEC, DECLARE, BEGIN, COMMIT, ROLLBACK, etc.); utility operations that can modify data or system state (COPY, LOAD, EXPORT, IMPORT, VACUUM, ANALYZE, and others); borderline cases such as REFRESH and OPTIMIZE, which could potentially alter metadata or materialized views. We also prevent the execution of commands that could reveal metadata or introduce side effects such as EXPLAIN statements, SELECT … INTO (treated as write operations), SELECT … FOR UPDATE or SELECT … FOR SHARE.

These AST-level checks complement platform controls (e.g., Databricks access policies) and enable fine-grained, query-specific enforcement.

The validated SQL is then executed on Databricks' Serverless SQL \cite{databricks_sql_serverless} environment, a fully managed, auto-scaling compute layer optimized for ad hoc querying over large datasets. This service automatically provisions and scales resources based on workload demand, eliminating the need for cluster management while ensuring low-latency execution.

\subsection{Interactive Graph Generation}

After executing an action plan, it is possible that the data returned for an action plan can be large. A practical consideration is the context length limitation inherent to large language models (LLMs) - passing extensive data directly into the model can exceed available context or degrade performance, and increase costs and latency. 

To address this issue, Ishara provides only the top 100 rows of the query result data as representative sample data to the prompt, along with metadata indicating the total size of the result data. The model is then prompted to generate a JavaScript function that takes data as input argument and outputs the code for creating an interactive visualization chart. The complete query result data is subsequently supplied to this function as the data argument.

Dynamic code execution is enabled through JavaScript, allowing real-time rendering of the generated visualizations within the user interface. However, executing model-generated code can present security risks. This can be mitigated in future by adopting controlled execution environments similar to those proposed by E2B \cite{e2b}.

\subsection{Data Explanation}
When the retrieved dataset exceeds a certain size threshold, Ishara limits the number of rows going in the prompt to maintain focus and efficiency. The model generates a concise natural-language explanation describing key patterns and insights observed in the data.

\subsection{Report}
The final report produced by Ishara contains the following components: a generated heading summarizing the overall query, and an action plan index displayed in the left panel for structured navigation. Each action plan item is presented sequentially in the right section of the report and includes: (i) a brief description of the analytical task, (ii) an interactive graph visualizing the corresponding results, (iii) a data explanation summarizing key insights, and (iv) an expandable interactive data table containing the underlying query results.

\section{Tech Stack}
The backend is developed in Python, using FastAPI for asynchronous API and Uvicorn as the high-performance ASGI server \cite{fastapi, uvicorn}. SQL$\rightarrow$AST conversion and processing are handled through sqlglot \cite{sqlglot}.

The agentic framework is built using Atomic Agents \cite{atomic_agents}, a lightweight modular framework for constructing agentic AI pipelines, developed on top of Instructor and Pydantic \cite{instructor, pydantic}, allowing structured model prompting, schema validation, and controlled execution flows. Three proprietary GPT models of our company are used within Ishara's pipeline: GPT-Instruct-Small, GPT-Instruct, and GPT-Reasoning. Each serves a distinct role in the system, ranging from lightweight instruction following to complex multi-step reasoning. For reference, these models are approximately comparable in capability to Qwen3-30B-A3B-Instruct-2507, Qwen3-235B-A22B-Instruct-2507, and Qwen3-235B-A22B-Thinking-2507, respectively \cite{qwen3}.

The frontend is implemented in React using Vite.js \cite{reactjs, vitejs}. For visualization, Ishara employs Chart.js \cite{chartjs} to render interactive visualizations. DataTables.net \cite{datatables} is used for interactive tables equipped with functionalities of dynamic column sorting and an integrated search bar to support efficient data exploration.

\section{Evaluation and Observations}

A total of 75 user queries, 25 each across three difficulty levels, were used for evaluation, generating 732 action plans in total. L1 quesions are direct and unambiguous, answerable from a single table with basic filters or aggregations; L2 questions are multi-constraint queries requiring comparisons, joins, or trend analysis; L3 questions are complex, ambiguous queries, involving derived metrics, requiring explicit assumptions, or multi-hop reasoning across tables or time.

The evaluation focused on three key modules: Action Plan Index, Text2SQL+AST, and Graph Generation. For Action Plan Index, each action plan was manually labeled as relevant or non-relevant to the user query. Relevance was judged by whether it could contribute meaningfully to the answer without diverging from context. For Text2SQL+AST, metrics recorded SQL executability, latency, and accuracy of the query. Queries were manually validated to ensure correctness and completeness of results. For Graph Generation, graphs were assessed manually for successful rendering and clarity, recording failure if the graph failed to load or was visually unintelligible. Final report quality was rated on a 1–5 scale: 1 = failed, 2 = partially relevant data, 3 = partially answered, 4 = mostly answered, and 5 = fully answered. All metrics (except latency) were averaged across queries.

Table \ref{tab:eval_main} summarizes module-wise results. L1 queries achieved perfect scores (5.0), as at least one action plan reliably produced a complete answer. L2 averaged 4.33, mostly with successful reports. L3 scored 3.25, observed to be skewed with either good successesful reports or failured reports due to complexity and data limitations.

Additional observations include:
\begin{itemize}
\item Action Plan Relevancy: Relatively low for L1 due to overgeneration of plans; beneficial for L3, where multidimensional plans improved coverage. L2 often contained redundant or similar plans.
\item SQL Execution: Execution rates declined with query difficulty; however, most successful SQLs were accurate, minimizing risk of incorrect analyses.
\item Graphs: L2 visualizations were often crowded, whereas L3 outputs were more well summarized. All successfully rendered graphs were interactive.
\end{itemize}

\begin{table*}[]
\begin{center}
\caption{Evaluation of Key Modules}
\label{tab:eval_main}
\begin{tabular}{|l|l|l|l|l|}
\hline
\multicolumn{1}{|c|}{\textbf{Module}} & \multicolumn{1}{c|}{\textbf{Evaluation Metric}} & \multicolumn{1}{c|}{\textbf{L1 Qs}} & \multicolumn{1}{c|}{\textbf{L2 Qs}} & \multicolumn{1}{c|}{\textbf{L3 Qs}} \\ \hline
Action Plan Index                     & Action plan relevancy (\%)                      & 83.3\%                              & 72.9\%                              & 85.0\%                              \\ \hline
Text2SQL + AST                        & Median latency / p95 / p99 (s)                  & 1.70 / 14.7 / 23.6                  & 18.3 / 39.9 / 95.4                  & 36.9 / 75.6 / 141.6                 \\ \hline
                                      & Successful SQL execution (\%)                   & 93.4\%                              & 87.2\%                              & 72.3\%                              \\ \hline
                                      & Accuracy of executed SQL (\%)                   & 95.2\%                              & 88.9\%                              & 87.2\%                              \\ \hline
Graph Generation                      & Graph loads and is clear (\%)                   & 92.0\%                              & 74.0\%                              & 80.6\%                              \\ \hline
                                      & Graph interactivity (\%)                        & 100\%                               & 100\%                               & 100\%                               \\ \hline
Overall Report                        & Report quality rating (1–5)                     & 5.00                                & 4.33                                & 3.25                                \\ \hline
\end{tabular}
\end{center}
\end{table*}

In Table \ref{tab:eval_gpt_compare}, we present observations on the behavior of different models across Ishara's modules, together with practical considerations that informed model selection. The comparison illustrates key latency–performance trade-offs, guiding the choice of the most effective model for each system component.

\begin{table*}[]
\begin{center}
\caption{Comparing GPTs - Observations on nature of models for modules of the system}
\label{tab:eval_gpt_compare}
\resizebox{\textwidth}{!}{
\begin{tabular}{|l|l|l|l|l|}
\hline
\multicolumn{1}{|c|}{\textbf{Module / Observation}} & \multicolumn{1}{c|}{\textbf{GPT-Instruct-Small}}                                                                             & \multicolumn{1}{c|}{\textbf{GPT-Instruct}}                                                                      & \multicolumn{1}{c|}{\textbf{GPT-Reasoning}}                   & \multicolumn{1}{c|}{\textbf{Selected Model and Rationale}}                                                     \\ \hline
Latency                                             & Low                                                                                                                          & Moderate                                                                                                        & High                                                          & –                                                                                                              \\ \hline
Heading Generation                                  & Natural and readable, slightly verbose                                                                                       & Balanced and polished phrasing                                                                                  & Concise and technical, less natural                           & \begin{tabular}[c]{@{}l@{}}GPT-Small: \\ Non-critical module; lowest latency preferred\end{tabular}            \\ \hline
Action Plan Index Generation                        & Conceptual and narrative, limited execution detail                                                                           & Well-organized but includes some generic descriptions                                                           & Highly executable, occasionally verbose with technical detail & \begin{tabular}[c]{@{}l@{}}GPT-Reasoning: \\ Strong reasoning for structured plan generation\end{tabular}      \\ \hline
Tool Selection and Orchestration                    & \begin{tabular}[c]{@{}l@{}}Fast convergence;\\ limited multi-step handling for complex queries\end{tabular}                  & Performs multi-step reasoning; occasional redundancy in steps                                                   & Deep multi-step reasoning, higher latency                     & \begin{tabular}[c]{@{}l@{}}GPT-Reasoning: \\ Best orchestration and reasoning quality\end{tabular}             \\ \hline
Text2SQL                                            & Fast, simple queries; fails on complex logic                                                                                 & Strong SQL generation, sometimes over-engineered                                                                & Reliable SQL with robust case handling                        & \begin{tabular}[c]{@{}l@{}}GPT-Reasoning: \\ Consistent and accurate SQL generation\end{tabular}               \\ \hline
Graph Generation                                    & Simple visualizations; prone to clutter                                                                                      & \begin{tabular}[c]{@{}l@{}}Clean, reliable charts with rich interactivity;\\ sometimes overcrowded\end{tabular} & Accurate and clear charts; less interactivity                 & \begin{tabular}[c]{@{}l@{}}GPT-Instruct: \\ Balanced clarity and latency\end{tabular}                          \\ \hline
Data Explanation                                    & \begin{tabular}[c]{@{}l@{}}Readable but high-level; limited uncertainty handling;\\ may add unsupported details\end{tabular} & Clear, data-anchored explanations with templated phrasing                                                       & Analytical and specific; produces actionable insights         & \begin{tabular}[c]{@{}l@{}}GPT-Instruct: \\ Balanced accuracy and latency for mid-importance module\end{tabular} \\ \hline
\end{tabular}
}
\end{center}
\end{table*}

\begin{figure*}[htbp]
\centerline{\resizebox{\linewidth}{!}{\includegraphics{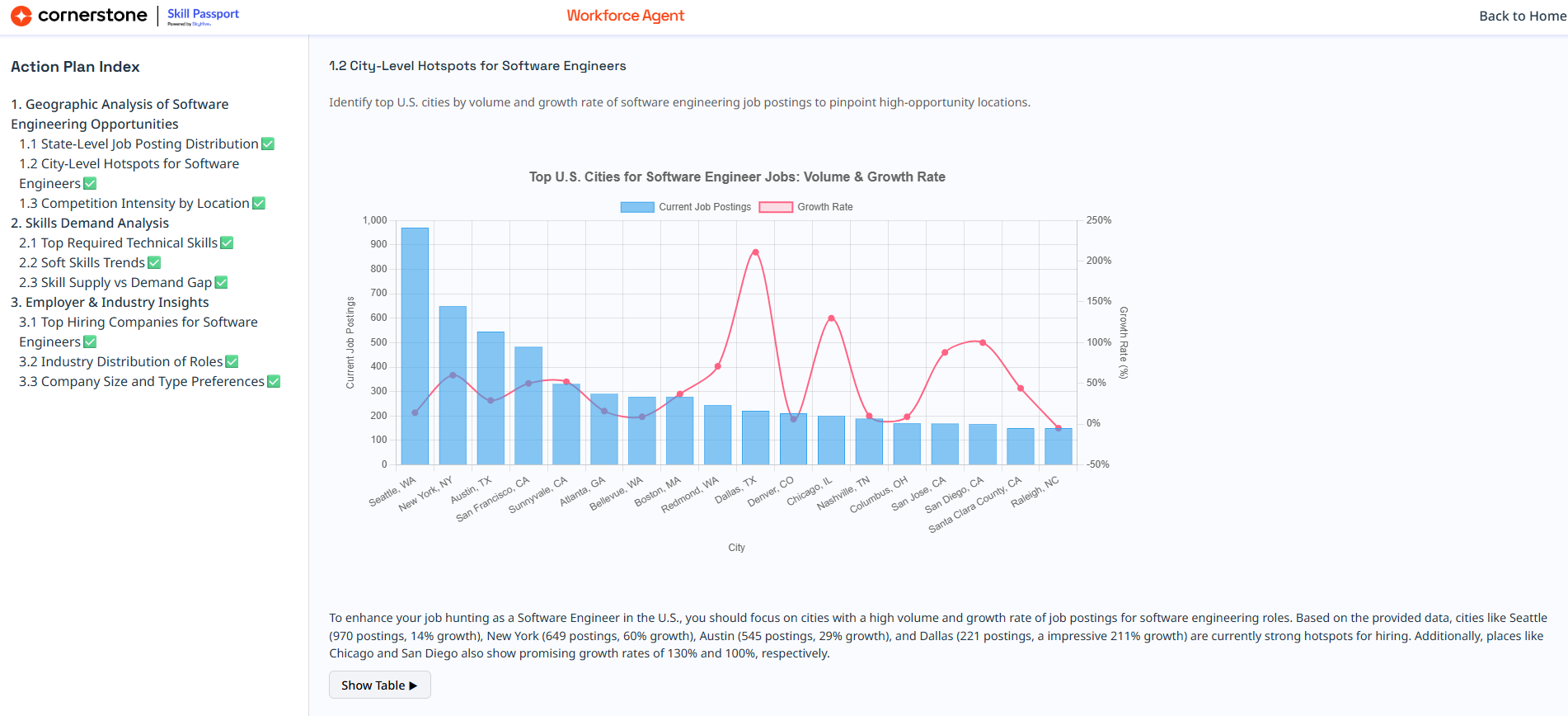}}}
\caption{Output of an action plan in Ishara (User inputs - Persona: "I am a Software Engineer."; Query: "I am actively job hunting in US. How can I increase my chances of getting hired?”)}
\label{sample-output2}
\end{figure*}

\begin{figure*}[htbp]
\centerline{\resizebox{\linewidth}{!}{\includegraphics{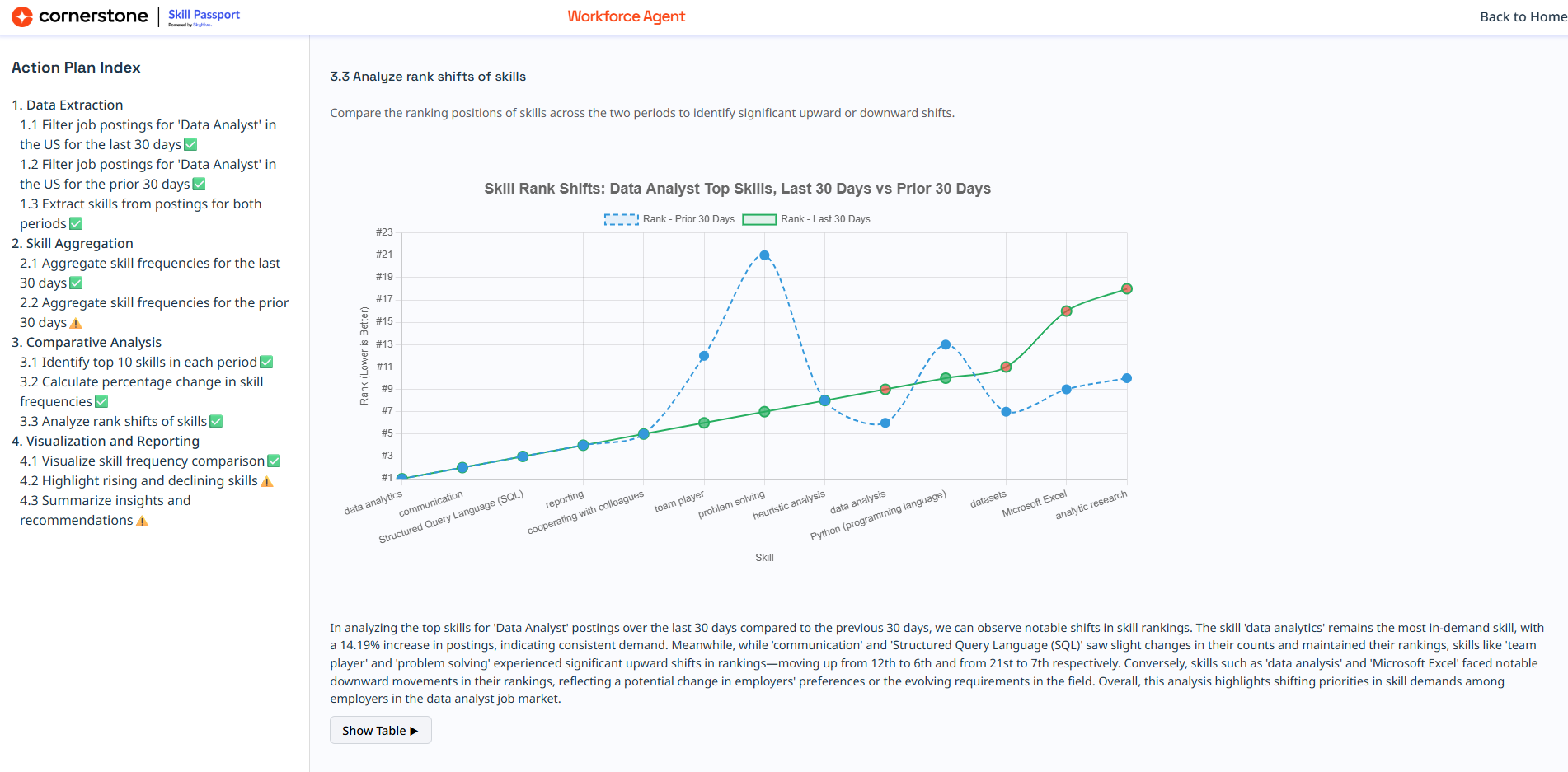}}}
\caption{Output of an action plan in Ishara (User inputs - Persona: "I am a workforce analyst."; Query: "Compare the top 10 skills for Data Analyst postings in US over the past 30 days versus the prior 30 days. Explain how you get to the answer.”)}
\label{sample-output}
\end{figure*}

Figures \ref{sample-output2} and \ref{sample-output} display sample outputs of Ishara.

\section{Limitations and Future Work}

\begin{itemize}

\item Remote code execution: Generated code execution is unsafe in graph generation module. Future versions may support secure remote code execution for graph generation.

\item Conversational interaction: Integrate an interface that allows users to explore and expand on each action plan subpoint for deeper analysis.

\item Sequential reasoning: Future iterations may enable adaptive execution of action plans, allowing subsequent steps to incorporate insights or outputs from previously executed ones for improved contextual reasoning.

\item Overall summary: Generate an aggregated summary that condenses insights from all action plans into a short, actionable overview.

\item Persistent dashboards: Enable saving dashboards and supporting live updates as underlying labor market data changes.

\item Module Improvements: Enhancements include a more concise action plan index, controlled data density in graphs, and improved SQL execution reliability.

\end{itemize}

\section{Conclusion}

This work presented Ishara, an agentic system for answering complex workforce and labor-market questions through data-grounded, dynamically visualized reports. By integrating proprietary GPT models with tools, agent orchestration, structured SQL-to-AST governance, and secure data lake access, Ishara demonstrates how large language models can operate safely and effectively within high-stakes, data-intensive analytical environments.

The system moves beyond static dashboards and conventional BI chatbots by supporting open-ended, persona-aware queries and generating reproducible, interactive reports that connect natural language reasoning with verifiable empirical evidence. Architectural decisions such as action plan index, AST-based normalization and guardrails, modular GPT assignment, and lightweight visualization pipelines strike a balance between flexibility, accuracy, and governance.

In practice, Ishara shows strong potential for scalable labor intelligence - empowering organizations, researchers, and policymakers to examine shifting skill trends, emerging occupations, and technology-driven transformations in the workforce with unprecedented interactivity and transparency. Future work will focus on enhancing sequential reasoning between action plans, improving accuracies across its modules, and introducing secure remote execution environments for dynamic visualizations, advancing Ishara toward a fully autonomous and interpretable workforce intelligence platform.


\bibliographystyle{IEEEtran}
\bibliography{ishara}

\end{document}